\documentclass[journal,twoside,web]{ieeecolor}
\usepackage{generic}
\usepackage{cite}
\usepackage{amsmath,amssymb}
\usepackage{graphicx}
\usepackage{booktabs}
\usepackage[hidelinks]{hyperref}

\usepackage{etoolbox}
\makeatletter
\apptocmd{\@sect}{\normalcolor}{}{\PackageError{centerline}{Heading color patch failed}{}}
\apptocmd{\@ssect}{\normalcolor}{}{\PackageError{centerline}{Heading color patch failed}{}}
\makeatother

\hypersetup{pdftitle={Centerline-Based Discriminative Band Sequence Encoding for Chromosome Classification and Polarity Prediction}}
\title{\fontsize{19}{23}\selectfont Centerline-Based Discriminative Band Sequence Encoding\\
for Chromosome Classification and Polarity Prediction\par}
\newcommand{\preprintauthors}{Wei-Hang Wu\textsuperscript{1}, Xian-Shi Zhang\textsuperscript{1}, Yi Lai\textsuperscript{2,3}, Kai-Fu Yang\textsuperscript{1}, Hui-Hui Ren\textsuperscript{4}, and Yong-Jie Li\textsuperscript{1,*}\\[5pt]
{\normalfont\fontsize{9}{10.5}\selectfont
\textsuperscript{1}Sichuan Cancer Hospital \& Institute, School of Life Science and Technology,\\
University of Electronic Science and Technology of China, Chengdu 610054, China\\
\textsuperscript{2}Center for Medical Genetics, West China Second University Hospital, Sichuan University, Chengdu 610041, China\\
\textsuperscript{3}Key Laboratory of Birth Defects and Related Diseases of Women and Children (Sichuan University),\\
Ministry of Education, Chengdu 610041, China\\
\textsuperscript{4}Laboratory Department, Xizang Autonomous Region Women and Children's Hospital, Lhasa 851414, China\\[3pt]
\textsuperscript{*}Corresponding author: Yong-Jie Li (\texttt{liyj@uestc.edu.cn})\par}}
\author{\preprintauthors}

\makeatletter
\def\@IEEEdynamictitlevspace{\vspace{1.25\baselineskip}}
\def\ps@preprint{%
  \let\@oddhead\@empty
  \let\@evenhead\@empty
  \def\@oddfoot{\hfil\normalfont\small\thepage\hfil}%
  \let\@evenfoot\@oddfoot}
\def\ps@preprintfirst{%
  \ps@preprint
  \def\@oddhead{\vbox to\headheight{\vss
    \normalfont\footnotesize
    \hbox to\textwidth{\hfil This work has been submitted to the IEEE for possible publication.\hfil}%
    \hbox to\textwidth{\hfil Copyright may be transferred without notice, after which this version may no longer be accessible.\hfil}}}%
  \let\@evenhead\@oddhead}
\makeatother

\begin{document}
\pagestyle{preprint}
\maketitle
\thispagestyle{preprintfirst}

\begin{abstract}
Chromosome classification and polarity prediction are critical to automated karyotyping, yet morphological diversity and interclass banding similarity complicate both tasks. Extracting band sequences along the centerline mitigates bending effects and preserves band order, but its effectiveness relies on accurate centerlines and discriminative representations. We systematically evaluate how centerline accuracy affects classification and propose Multi-Head Adaptive Normal Pooling (MANP) to capture local cross-sectional contrasts and Length-Guided Reorganization of Band Features (LGRF) to disambiguate similar banding patterns using intra-metaphase relative lengths. For joint prediction, our Symmetric Multi-Task Learning (SYM-MT) framework combines bidirectional modeling with class-conditioned polarity prediction, guaranteeing classification invariance and polarity equivariance under sequence reversal. Across four clinical datasets, classification generally improves with centerline accuracy, with the best automatic method trailing manual (ground-truth) centerlines by an average of 0.87 percentage points. Using manual centerlines, our classifier reaches 99.66\% accuracy in five-fold cross-validation. Without polarity priors, SYM-MT achieves 99.51\% classification and 99.55\% polarity accuracy, surpassing all baselines. Across three test sets with U-Net centerlines, our models outperform the strongest baselines by \mbox{0.59--11.77} and \mbox{1.64--11.48} percentage points in classification and joint accuracy, respectively, demonstrating cross-center generalization.
\end{abstract}


\section{Introduction}
\label{sec:introduction}

Accurate classification of individual chromosomes is a critical step in automated karyotyping. Although two-dimensional (\mbox{2-D}) models such as Varifocal-Net and KaryoNet achieve high overall accuracy~\cite{qin2019varifocal,xia2023karyonet}, extracting subtle local banding differences critical for distinguishing visually similar classes remains challenging~\cite{qin2019varifocal,chen2024karyoxpert}. On one hand, these methods do not explicitly model the intrinsic sequential ordering of banding patterns. On the other hand, spatial deformations complicate stable banding representation; notably, higher-resolution chromosomes ($\geq 550$ bands for analyzing subtle structural variations)~\cite{yunis1976high,silva2019european} exhibit more pronounced bending and overlapping~\cite{yang2010tutorial}, further impeding \mbox{2-D} feature extraction~\cite{li2024straightening,wang2026chromonext}. Consequently, classifiers must distinguish fine-grained banding cues across diverse chromosome shapes.

The centerline offers a natural coordinate system for aligning bent chromosomes~\cite{groen1989descriptors}. Stacking orthogonal cross-sections generates a straightened strip that makes band order, relative spacing, and intensity transitions explicit. While early methods leveraged density profiles and band transition sequences~\cite{piper1989feature,lundsteen1979transitions}, recent works like ChromoAxialFormer~\cite{wang2026axialformer} and ChromoNeXt~\cite{wang2026chromonext} directly model one-dimensional (\mbox{1-D}) banding sequences.

Despite validating axial representations, optimal extraction and interpretation of banding evidence along the centerline remain unresolved in three respects. First, sampling path accuracy governs which bands are captured: path truncation may omit terminal bands, and local errors can shift or skew cross-sections. Second, cross-sectional feature aggregation presents a trade-off: simple transverse averaging~\cite{wang2009automated} can wash out unilateral dark bands, whereas retaining fixed transverse positions~\cite{wang2026chromonext} leaves the network to locate discriminative contrast. Third, deceptive local cues can mislead classifiers~\cite{lu2026dvd}: resolution variations~\cite{drouin1991condensation} or atypical staining~\cite{howe2014chromosome,wang2003enhancement} may cause distinctive banding cues of one class~\cite{qin2019varifocal} to appear in another, triggering inter-class confusions~\cite{wang2026chromonext,yang2026chroma}.

Beyond banding fidelity, sequence interpretation also depends on band traversal order. In routine karyotyping, however, chromosome polarity is typically unknown before classification~\cite{ritter2001polarity}. Varifocal-Net and KaryoNet jointly predict chromosome class and polarity from \mbox{2-D} images, where polarity describes the relative heights of the short and long arms~\cite{qin2019varifocal,xia2023karyonet}. In a banding sequence, polarity indicates whether the short-arm end comes first or last, so reversing the sequence should invert the predicted polarity while leaving the predicted class unchanged. Although random reversal during training encourages the model to learn this relationship, it provides no architectural guarantee of classification invariance or polarity equivariance under sequence reversal~\cite{rath2024geometrical}. The challenge is therefore to make classification independent of the reading direction while exploiting directional cues in the banding sequence to determine chromosome polarity.

By examining how band information is acquired, preserved, and interpreted, we develop a discriminative band sequence encoding framework along the chromosome centerline for classification and polarity prediction. We first systematically assess how centerline accuracy affects band sampling and classification. To preserve discriminative cues, we introduce multi-head adaptive normal pooling (MANP), which adaptively combines complementary features across each cross-section. To disambiguate similar local banding patterns across classes, we propose length-guided reorganization of band features (LGRF), which uses relative chromosome length within a karyogram~\cite{wang2009automated,wang2024integral} as a global morphological reference to reweight local band features. For chromosomes of unknown polarity, our symmetric multi-task learning (SYM-MT) framework combines bidirectional sequence modeling with class-conditioned polarity prediction (CCP) to jointly predict class and polarity.

We evaluated our approach on 15,313 chromosomes from three clinical centers and 2,985 individual chromosome images from the public CIR-Net dataset~\cite{lin2022cirnet}. Controlled experiments showed that more accurate centerlines generally improved classification. MANP improved classification accuracy with both manual (ground-truth) and automatically extracted centerlines, and LGRF yielded further gains, bringing accuracy to 99.66\% in internal five-fold cross-validation with manual centerlines. Reversal augmentation alone fell short of the classification accuracy achieved with known polarity, whereas SYM-MT narrowed this gap and CCP further improved polarity accuracy. Even with automatically extracted centerlines, our models surpassed the strongest baselines in classification accuracy on all three clinical test sets and in joint accuracy on all four clinical datasets.

This work makes four contributions.
\begin{enumerate}
\item We systematically investigate how the geometric accuracy of centerlines affects band sampling and chromosome classification, providing an empirical basis for modeling band sequences along the centerline.
\item We propose a discriminative band sequence encoding strategy that integrates local band features with global morphology, using MANP to adaptively extract complementary cross-sectional features and LGRF to better distinguish classes with similar banding patterns.
\item Our SYM-MT architecture guarantees classification invariance and polarity equivariance under sequence reversal, while CCP exploits class-specific directional cues to improve polarity prediction.
\item Systematic multicenter experiments show that our models outperform existing methods in chromosome classification and joint prediction and generalize well across centers with different banding resolutions.
\end{enumerate}

\section{Related Work}
\label{sec:related-work}

\subsection{Chromosome Classification}
Early chromosome classifiers relied on handcrafted morphological and banding features. Piper and Granum~\cite{piper1989feature} systematically assessed the discriminative power of global shape features, while Groen et al.~\cite{groen1989descriptors} proposed 2-D local band descriptors and compared them with conventional global band descriptors. Handcrafted features, however, can miss complex variations in chromosome shape and banding.

Deep networks learn directly from chromosome images, reducing reliance on handcrafted features. CIR-Net~\cite{lin2022cirnet} trains Inception-ResNet on images rotated at multiple angles. To distinguish visually similar chromosomes, Varifocal-Net~\cite{qin2019varifocal} localizes discriminative regions and fuses local and global features across two scales. KaryoNet~\cite{xia2023karyonet} further models dependencies among chromosomes within a karyotype through masked feature interaction and assigns classes via differentiable combinatorial optimization. These models learn banding patterns implicitly, with little guidance on which fine-grained band features to extract.

Recent studies therefore incorporate banding information explicitly into deep representation learning. KaryoXpert~\cite{chen2024karyoxpert} concatenates band descriptors with convolutional features for deep metric learning with a triplet loss. G-CRL~\cite{cai2026gcrl} combines supervised contrastive learning with G-band reconstruction to improve classification robustness across centers. CHROMA~\cite{yang2026chroma} uses a higher masking ratio in band regions during self-supervised pretraining to learn fine-grained band features. However, bending alters the 2-D arrangement of bands, complicating comparisons across chromosome shapes. Li et al.~\cite{li2024straightening} mitigated this effect by straightening chromosome images, while the natural order of bands along the centerline lends itself to direct sequence modeling~\cite{wang2026axialformer,wang2026chromonext}.

\begin{figure*}[!t]
\centering
\includegraphics[width=\textwidth]{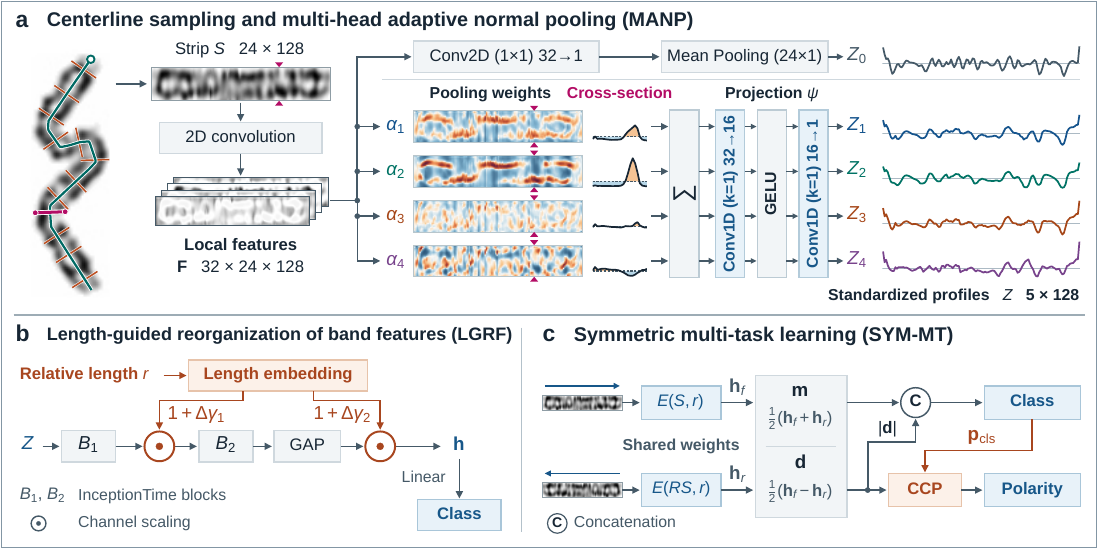}
\caption{Overall architecture of the proposed model for chromosome classification and polarity prediction. (a) Cross-sections (orange) along the centerline (teal) form strip $S$ after standardization. MANP combines the mean-branch profile $Z_0$ and four adaptive profiles $Z_1$--$Z_4$ into a band sequence $Z$. The curves show each head's pooling weights for the cross-section marked in magenta, with uniform weights as dashed lines. (b) LGRF uses relative chromosome length $r$ within the karyogram to rescale feature channels before $B_2$ and after global average pooling (GAP). (c) SYM-MT encodes both reading directions with shared weights. Reversal-invariant features determine the chromosome class, while the class-conditioned polarity (CCP) head uses class probabilities and the directional difference $\mathbf d$ to identify the short-arm end.}
\label{fig:overview}
\end{figure*}

\subsection{Band Representation and Sequence Modeling}
Traditional axial band representation involves centerline localization, density profile construction, and band feature extraction. Piper and Granum~\cite{piper1989feature} located centerlines by skeletonizing binary masks, while Kao et al.~\cite{kao2008profile} connected the midpoints of cross-sections sampled in multiple directions. Both methods are sensitive to contour irregularities, yet few studies have systematically examined how centerline errors affect band sampling and classification. To construct density profiles, Groen et al.~\cite{groen1989descriptors} extracted axial intensities by piecewise linear straightening and projection, X.~Wang et al.~\cite{wang2009automated} averaged cross-sectional intensities, and Kao et al.~\cite{kao2008profile} adaptively interpolated between the mean and median to limit the influence of outliers. Band transition sequences~\cite{lundsteen1979transitions} describe local bands through peak heights, peak-to-valley differences, and peak positions, whereas weighted density distributions (WDDs)~\cite{wang2009automated} use spatial weighting functions to characterize global banding patterns. However, a single intensity per cross-section can obscure local contrast, and handcrafted descriptors may miss complex spatial dependencies among bands.

To preserve cross-sectional intensity variations and learn spatial dependencies among bands directly, ChromoAxialFormer~\cite{wang2026axialformer} and ChromoNeXt~\cite{wang2026chromonext} combine multiple samples along each centerline normal with local curvature and aspect ratio to form multichannel axial sequences. The former pairs multiscale 1-D dilated convolutions with a dynamically masked Transformer, whereas the latter uses 1-D convolutions with progressively larger kernels and an auxiliary masked reconstruction task. However, both methods map fixed transverse positions to input channels, potentially limiting their use of complementary discriminative cues across each cross-section.

In band sequence modeling, relative chromosome length provides an additional morphological cue for distinguishing classes with similar local banding patterns. X.~Wang et al.~\cite{wang2009automated} normalized chromosome length within each metaphase cell and fed it alongside band features into neural networks for chromosome grouping and within-group classification. J.~Wang et al.~\cite{wang2024integral} used grouping-guided feature interaction to model relative length differences within a karyotype and refine class assignments. Both approaches rely on relative length primarily as a separate morphological feature or a relational cue among chromosomes, making limited use of it to reweight local band features when distinguishing classes with similar banding patterns.

\subsection{\texorpdfstring{Joint Modeling of Chromosome Class and Polarity}{Joint Modeling of Chromosome Class and Polarity}}
The reading direction of a band sequence can affect chromosome classification, while class-specific banding patterns can help determine polarity. Ritter and Pesch~\cite{ritter2001polarity} extracted handcrafted features from each density profile in both directions and, under karyotype-level assignment constraints, summed the two weighted class-conditional likelihoods for classification or used their maximum to jointly estimate class and polarity. J.~Wang et al.~\cite{wang2024integral} fed the predicted class and chromosome image into a separate polarity network to distinguish the short and long arms.

To exploit this complementarity, the model proposed by Zhang et al.~\cite{zhang2021interleaved} shares multiscale image features across chromosome classification, polarity prediction, and bend point detection, while KaryoNet~\cite{xia2023karyonet} models contextual relationships among chromosomes within a karyotype to jointly predict chromosome class and polarity. However, both models rely primarily on shared 2-D image features to link the two tasks, make limited use of class-specific directional cues, and do not explicitly account for classification invariance and polarity equivariance under band sequence reversal.

\section{Methods}
\label{sec:methods}
\subsection{Task Definition and Overview}
\label{sec:tasks}

Given the grayscale image, instance mask, and centerline of chromosome $i$, we define two tasks according to whether polarity is known. For single-task classification with known polarity, we sample along the centerline from the manually verified short-arm end to the long-arm end to predict the class $y_i\in\{1,\ldots,22,\mathrm{X},\mathrm{Y}\}$. When polarity is unknown, we randomize the reading direction of the band sequence and jointly predict $y_i$ and polarity $o_i$, where $o_i=0$ and $o_i=1$ indicate that the short-arm end comes first and last, respectively.

As shown in Fig.~\ref{fig:overview}, we sample a strip along the centerline, use MANP to pool cross-sectional features into a multichannel band sequence, and reorganize band features with LGRF when other chromosomes from the same karyogram are available. We then extend the classifier to joint class and polarity prediction.

\subsection{Centerline-Based Band Sampling}
\label{sec:sampling}

To preserve band order and transverse intensity profiles, we select $T=128$ points $\mathbf c_t$ at equal arc length intervals along the centerline and extract intensities along each unit normal $\mathbf n_t$ derived from the local tangent (Fig.~\ref{fig:overview}(a)).

To avoid including excess background or missing parts of bands, we estimate a sampling width $W$ from each chromosome's mask and keep it constant along the chromosome. At densely spaced centerline points, we measure the width of the contiguous foreground interval containing each point along its local normal and set $W$ to the 25th percentile of valid widths to limit the influence of unusually wide cross-sections.

\begin{figure}[!t]
\centering
\includegraphics[width=\columnwidth]{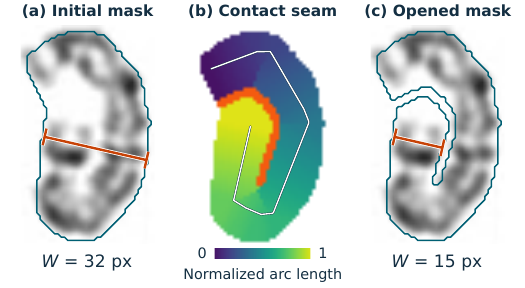}
\caption{Correction of sampling width at a site of chromosome self-contact. (a) The cross-section spans two touching segments. (b) Colors encode normalized arc length at the nearest point on the manual centerline. An abrupt change marks the contact seam (orange). (c) Removing the seam from the mask confines the cross-section to one segment, reducing the estimated sampling width $W$ from 32 to 15 pixels.}
\label{fig:mask}
\end{figure}

When a chromosome bends back on itself, a cross-section may span two touching segments in the mask, inflating $W$ (Fig.~\ref{fig:mask}). Since these segments are adjacent in the image but far apart along the centerline, we assign each foreground pixel the normalized arc length coordinate of the nearest point on the manually annotated centerline, separate the segments where this coordinate changes abruptly between neighboring pixels, and re-estimate $W$. Only the mask changes, leaving the image and centerline intact.

At each $\mathbf c_t$, we sample $H=24$ equally spaced offsets $v_j$ in $[-(W-1)/2,(W-1)/2]$ along $\mathbf n_t$ and bilinearly interpolate the original grayscale image $I$ to obtain the strip
\begin{equation}
    \widetilde S_{jt}=I\bigl(\mathbf c_t+v_j\mathbf n_t\bigr).
\end{equation}
The mask only determines the sampling width. Standardizing the entire strip yields the input \mbox{$S\in\mathbb R^{H\times T}$}.

\subsection{Multi-Head Adaptive Normal Pooling}
\label{sec:manp}

Because the transverse locations of discriminative features vary along the chromosome and different regions can provide complementary cues, we propose multi-head adaptive normal pooling (MANP), which combines a mean branch that preserves the overall response of each cross-section with adaptive heads that capture local features from different regions.

A 2-D convolutional encoder extracts local intensity and texture features from $S$ (Fig.~\ref{fig:overview}(a)), yielding $\mathbf F\in\mathbb R^{C\times H\times T}$ with $C=32$. Let $\mathbf F_{jt}\in\mathbb R^C$ denote the feature vector at transverse sample $j$ and axial position $t$. The mean branch projects each vector to a scalar via a learned affine map $q$ and averages along the normal to obtain $z_{0t}=\frac{1}{H}\sum_{j=1}^{H}q(\mathbf F_{jt})$.

The adaptive branch uses local band features from the current and neighboring cross-sections to generate a score map $\mathbf G=\phi(\mathbf F)\in\mathbb R^{K\times H\times T}$ for $K=4$ heads. The scoring network $\phi$ comprises a $3\times9$ depthwise convolution, group normalization, GELU, and a $1\times1$ pointwise convolution. To guide the heads toward complementary transverse regions, we assign each head a Gaussian prior with a distinct center, add its positional bias \mbox{$b_{kj}=-\beta(x_j-\mu_k)^2/(2\sigma_b^2)$} to the feature score $g_{kjt}$, and apply softmax across the cross-section to obtain the pooling weights
\begin{equation}
\alpha_{kjt}=\frac{\exp(g_{kjt}+b_{kj})}{\sum_{j'=1}^{H}\exp(g_{kj't}+b_{kj'})}.
\end{equation}
Here, $x_j\in[-1,1]$ is the normalized transverse coordinate. We set the four prior centers $\mu_k$ to $-0.6$, $-0.2$, $0.2$, and $0.6$, the prior strength to $\beta=0.1$, and the spatial scale to $\sigma_b=0.6$.

To retain information across channels, each head pools the full feature vectors along the normal before applying a shared nonlinear projection $\psi$ to obtain a scalar band response,
\begin{equation}
\mathbf u_{kt}=\sum_{j=1}^{H}\alpha_{kjt}\mathbf F_{jt},\qquad z_{kt}=\psi(\mathbf u_{kt}).
\end{equation}
Shared across heads and axial positions, $\psi$ uses two pointwise 1-D convolutions separated by GELU to reduce the channel count from 32 to 16 and then to 1.

We standardize each profile independently along the axis, $Z_k=\operatorname{Norm}_t([z_{k1},\ldots,z_{kT}])$ for $k=0,\ldots,K$, and stack the mean and adaptive profiles into a multichannel band sequence $Z\in\mathbb R^{5\times128}$ for the axial feature encoder.

\subsection{Length-Guided Reorganization of Band Features}
\label{sec:length}

When classes share similar local banding patterns, overreliance on otherwise discriminative local cues can lead to misclassification. Since these chromosomes may still differ in relative length, we propose length-guided reorganization of band features (LGRF), which uses relative length as a global morphological reference to adaptively reweight local band features.

To reduce the effects of variation in chromosome condensation and imaging scale across metaphase cells, we define relative length as $r_i=L_i/\operatorname{median}_{j\in\mathcal G} L_j$, where $L_i$ is the centerline arc length before resampling and $\mathcal G$ contains all chromosomes analyzed in the same karyogram. We standardize the log ratio as $\ell_i=(\log r_i-\mu)/\sigma$, using the training-fold mean $\mu$ and standard deviation $\sigma$ throughout evaluation. By default, strip sampling and length measurement use the same centerline source.

Two InceptionTime~\cite{ismailfawaz2020inceptiontime} residual blocks, $B_1$ and $B_2$, encode $Z$ (Fig.~\ref{fig:overview}(b)). Drawing on feature-wise linear modulation (FiLM)~\cite{perez2018film}, LGRF applies two independent affine maps to a shared length embedding to generate stage-specific channel adjustments,
\begin{equation}
\mathbf e_i=\operatorname{GELU}(\mathbf w_\ell\ell_i+\mathbf b_\ell),\quad
\Delta\boldsymbol\gamma_s=W_s\mathbf e_i+\mathbf b_s.
\end{equation}
Here, $s\in\{1,2\}$, $\mathbf e_i\in\mathbb R^{16}$, $W_s\in\mathbb R^{128\times16}$, and $\mathbf b_s\in\mathbb R^{128}$.

The first stage reweights the output channels of $B_1$ to guide how $B_2$ combines local band features. The second reweights channels after global average pooling (GAP) to adjust each global feature's contribution to classification. With channel scale factors $\boldsymbol\gamma_s=\mathbf 1+\Delta\boldsymbol\gamma_s$, we obtain
\begin{equation}
U=\boldsymbol\gamma_1\odot B_1(Z),\quad
\mathbf h=\boldsymbol\gamma_2\odot\operatorname{GAP}(B_2(U)).
\end{equation}
Here, $\odot$ denotes elementwise multiplication, with first-stage scale factors shared across axial positions. We denote the full encoding by $\mathbf h=E(S,r)$.

\subsection{Symmetric Multi-Task Learning}
\label{sec:joint}

When polarity is unknown, classification must be independent of reading direction, whereas polarity prediction requires directional cues. We therefore propose symmetric multi-task learning (SYM-MT), which derives task-specific representations from the symmetric and antisymmetric components of bidirectional encodings.

Let $R$ reverse the axial order of $S$ while preserving the transverse order within each cross-section. As shown in Fig.~\ref{fig:overview}(c), the shared encoder $E$ yields forward and reverse features $\mathbf h_f=E(S,r)$ and $\mathbf h_r=E(RS,r)$, which we decompose into symmetric and antisymmetric components,
\begin{equation}
\mathbf m=\frac{\mathbf h_f+\mathbf h_r}{2},\qquad
\mathbf d=\frac{\mathbf h_f-\mathbf h_r}{2}.
\end{equation}
To retain discriminative differences that averaging alone may obscure, we concatenate the mean response $\mathbf m$ with the elementwise absolute value of the directional difference $\mathbf d$ to form the reversal-invariant feature $\mathbf h_{\mathrm{cls}}=[\mathbf m,|\mathbf d|]$ and pass it through a linear layer and softmax to obtain class probabilities \mbox{$\mathbf p_{\mathrm{cls}}=\operatorname{softmax}(W_{\mathrm{cls}}\mathbf h_{\mathrm{cls}}+\mathbf b_{\mathrm{cls}})\in\mathbb R^{24}$}.

Because arm length ratios and banding patterns vary across classes, the directional cues for identifying the short-arm end are class specific. Our class-conditioned polarity prediction (CCP) head uses the predicted class probabilities to adjust the weights of the antisymmetric features $\mathbf d$,
\begin{equation}
\begin{gathered}
\mathbf w_{\mathrm{pol}}=\mathbf w+W_{\mathrm p}^{\top}\operatorname{stopgrad}(\mathbf p_{\mathrm{cls}}),\\
s_{\mathrm{pol}}=\mathbf w_{\mathrm{pol}}^{\top}\mathbf d,\quad
\mathbf p_{\mathrm{pol}}=\operatorname{softmax}([-s_{\mathrm{pol}},s_{\mathrm{pol}}]).
\end{gathered}
\end{equation}
Each row of $W_{\mathrm p}$ adjusts the shared weights $\mathbf w$ for one class, and $\operatorname{stopgrad}$ blocks gradients from the polarity loss to the classification head. The entries of $\mathbf p_{\mathrm{pol}}$ give the probabilities that the short-arm end comes first or last, respectively.

At inference, reversing the strip at fixed relative length $r$ preserves $\mathbf m$ and negates $\mathbf d$, leaving $\mathbf p_{\mathrm{cls}}$ and hence $\mathbf w_{\mathrm{pol}}$ unchanged while reversing the sign of the bias-free score $s_{\mathrm{pol}}$. The predictions therefore satisfy
\begin{equation}
\begin{aligned}
\mathbf p_{\mathrm{cls}}(RS,r)&=\mathbf p_{\mathrm{cls}}(S,r),\\
\mathbf p_{\mathrm{pol}}(RS,r)&=P\mathbf p_{\mathrm{pol}}(S,r),
\end{aligned}
\end{equation}
where $P$ is the permutation matrix that swaps the polarity probabilities. SYM-MT thus guarantees classification invariance and polarity equivariance under sequence reversal.

\subsection{Training Objectives}
\label{sec:objectives}

For single-task classification, a linear layer followed by softmax maps $\mathbf h$ to 24 class probabilities. Both models use class-weighted cross-entropy $\mathcal L_{\mathrm{cls}}$ with weights inversely proportional to class frequencies in the training fold. For joint prediction, we add a two-class cross-entropy loss $\mathcal L_{\mathrm{pol}}$ for polarity, giving the unified task loss
\begin{equation}
\mathcal L_{\mathrm{task}}=\mathcal L_{\mathrm{cls}}+\lambda_{\mathrm{pol}}\mathcal L_{\mathrm{pol}},
\end{equation}
where $\lambda_{\mathrm{pol}}$ is 0 for classification alone and 1 for joint prediction. At each epoch of joint training, we reverse each strip with probability 0.5 and update its polarity label accordingly, whereas evaluation uses a fixed random reading direction for each chromosome.

\section{Experiments}
\label{sec:experiments}

\subsection{Datasets and Evaluation Protocols}
\label{sec:datasets}

\begin{table}[!t]
\caption{Dataset Composition and Evaluation Tasks}
\label{tab:data}
\centering\footnotesize
\setlength{\tabcolsep}{1.5pt}
\begin{tabular*}{\columnwidth}{@{\extracolsep{\fill}}lrrrl@{}}
\toprule
Dataset & Cases & Karyograms & Chromosomes & Evaluation tasks \\
\midrule
Internal & 126 & 126 & 5,330 & Single-task \& joint \\
External-A & 99 & 99 & 4,227 & Single-task \& joint \\
External-B & 57 & 57 & 2,371 & Single-task \& joint \\
External-C & 27 & 81 & 3,385 & Single-task \& joint \\
CIR-Net set & --- & --- & 2,985 & Single-task only \\
\bottomrule
\end{tabular*}
\end{table}

\begin{table*}[!t]
\caption{Geometric error and chromosome classification performance across centerline extraction methods (\%). Classification metrics are shown as mean $\pm$ SD across five folds. Bold marks the best results among automatic methods.}
\label{tab:geometry}
\centering\footnotesize
\setlength{\tabcolsep}{2pt}
\begin{tabular*}{\textwidth}{@{\extracolsep{\fill}}l*{12}{c}@{}}
\toprule
& \multicolumn{3}{c}{Internal (five-fold CV)} & \multicolumn{3}{c}{External-A} & \multicolumn{3}{c}{External-B} & \multicolumn{3}{c}{External-C} \\
\cmidrule(lr){2-4}\cmidrule(lr){5-7}\cmidrule(lr){8-10}\cmidrule(lr){11-13}
Centerline & RMS $\downarrow$ & Acc. $\uparrow$ & F1 $\uparrow$ & RMS $\downarrow$ & Acc. $\uparrow$ & F1 $\uparrow$ & RMS $\downarrow$ & Acc. $\uparrow$ & F1 $\uparrow$ & RMS $\downarrow$ & Acc. $\uparrow$ & F1 $\uparrow$ \\
\midrule
BPE & 4.43 & 97.05$\pm$1.01 & 96.77$\pm$1.16 & 4.40 & 97.11$\pm$0.12 & 96.67$\pm$0.17 & 5.59 & 85.40$\pm$1.49 & 85.12$\pm$1.33 & 4.98 & 94.00$\pm$0.44 & 93.34$\pm$0.50 \\
PolySnake & 2.79 & 98.14$\pm$0.55 & 97.97$\pm$0.61 & 2.69 & 98.18$\pm$0.19 & 97.81$\pm$0.23 & 3.65 & 84.45$\pm$1.35 & 84.79$\pm$1.55 & 3.32 & 96.23$\pm$0.32 & 95.84$\pm$0.32 \\
DeformCL & 2.63 & 98.02$\pm$0.62 & 97.89$\pm$0.69 & 2.58 & 98.29$\pm$0.14 & 97.89$\pm$0.23 & \textbf{3.45} & 87.09$\pm$0.91 & \textbf{87.33}$\pm$1.26 & 3.22 & 96.31$\pm$0.48 & 95.91$\pm$0.46 \\
U-Net & \textbf{2.01} & \textbf{99.32}$\pm$0.44 & \textbf{99.16}$\pm$0.60 & \textbf{1.79} & \textbf{99.17}$\pm$0.16 & \textbf{98.77}$\pm$0.14 & 3.48 & \textbf{87.36}$\pm$0.49 & 87.17$\pm$0.74 & \textbf{2.48} & \textbf{97.14}$\pm$0.26 & \textbf{96.70}$\pm$0.24 \\
\midrule
Manual & 0.00 & 99.66$\pm$0.31 & 99.61$\pm$0.43 & 0.00 & 99.33$\pm$0.18 & 98.98$\pm$0.22 & 0.00 & 89.37$\pm$1.21 & 89.21$\pm$1.29 & 0.00 & 98.12$\pm$0.16 & 97.76$\pm$0.21 \\
\bottomrule
\end{tabular*}
\end{table*}

\subsubsection{Datasets}
We included 363 clinical karyograms from three hospitals (Table~\ref{tab:data}). West China Second University Hospital, Sichuan University, provided 126 for the internal dataset (Internal) and 99 for same-center testing (\mbox{External-A}). \mbox{External-B} and \mbox{External-C} came from Leshan Maternal and Child Health Care Hospital and Xizang Autonomous Region Women and Children's Hospital, respectively. Banding resolution was approximately 550 bands per haploid set for peripheral blood (Internal, \mbox{External-A}, and \mbox{External-C}) and 400 for amniotic fluid (\mbox{External-B}). We assigned class labels from karyotype reports verified by clinical experts and excluded abnormal chromosomes, retaining 15,313 chromosomes for single-task classification and joint class and polarity prediction. Ethics approval was obtained from West China Second University Hospital, Sichuan University (No.~\mbox{268, 2024}), Leshan Maternal and Child Health Care Hospital (No.~\mbox{LfyLL [2022] 007}), and Xizang Autonomous Region Women and Children's Hospital (No.~\mbox{qfeyy-2026047}). We also evaluated classification on 2,985 individual chromosome images from the public CIR-Net dataset~\cite{lin2022cirnet}.

\subsubsection{Evaluation protocols}
On Internal, we used stratified five-fold cross-validation grouped by karyogram. For both tasks, we computed all metrics on each validation fold using the checkpoint with the highest classification accuracy on that fold. We then froze model parameters and training-fold statistics for same-center testing on \mbox{External-A} and cross-center testing on \mbox{External-B} and \mbox{External-C}. No test set contributed to training, parameter fitting, or model selection.

On the public CIR-Net dataset, we conducted stratified five-fold cross-validation on individual chromosome images and a separate retrospective transfer evaluation using the five frozen models trained on Internal. Both sequence methods used U-Net in the absence of manual centerlines. We omitted LGRF because CIR-Net lacked a reliable within-karyogram length reference.

\subsubsection{Evaluation metrics}
We report top-1 accuracy and macro F1 over 24 classes. For joint models, we also report polarity accuracy and joint accuracy, the fraction of chromosomes with both predictions correct.

We averaged metrics across five validation folds or, for clinical testing and transfer, across five frozen models scored separately on each full dataset. Sample standard deviations reflect fold-to-fold or model-to-model variation, respectively.

\subsection{Implementation Details and Comparison Methods}

\subsubsection{Implementation details}
All experiments used a single NVIDIA GeForce RTX 3090 GPU (24~GB), Python 3.10, PyTorch 2.7.0, and CUDA 11.8. We trained both models from scratch for 50 epochs using AdamW with a batch size of 64, an initial learning rate of $10^{-3}$, weight decay of $10^{-4}$, and cosine learning rate decay.

\begin{table*}[!t]
\caption{Single-task chromosome classification performance across methods and datasets (\%). Accuracy and macro F1 are averaged over the five fold-specific models. Bold indicates the best result in each column.}
\label{tab:comparison}
\centering\footnotesize
\setlength{\tabcolsep}{2pt}
\begin{tabular*}{\textwidth}{@{\extracolsep{\fill}}l*{12}{c}@{}}
\toprule
 & \multicolumn{2}{c}{Internal} & \multicolumn{6}{c}{Clinical test sets} & \multicolumn{4}{c}{Public CIR-Net dataset} \\
\cmidrule(lr){2-3}\cmidrule(lr){4-9}\cmidrule(lr){10-13}
 & \multicolumn{2}{c}{Five-fold CV} & \multicolumn{2}{c}{External-A} & \multicolumn{2}{c}{External-B} & \multicolumn{2}{c}{External-C} & \multicolumn{2}{c}{Transfer} & \multicolumn{2}{c}{Five-fold CV} \\
\cmidrule(lr){2-3}\cmidrule(lr){4-5}\cmidrule(lr){6-7}\cmidrule(lr){8-9}\cmidrule(lr){10-11}\cmidrule(lr){12-13}
Method & Acc. & F1 & Acc. & F1 & Acc. & F1 & Acc. & F1 & Acc. & F1 & Acc. & F1 \\
\midrule
ResNet-18 & 96.59 & 96.36 & 96.30 & 95.75 & 66.08 & 65.29 & 70.53 & 69.96 & 79.81 & 78.28 & 93.50 & 93.19 \\
CIR-Net & 96.51 & 96.45 & 96.64 & 96.27 & 67.86 & 66.76 & 75.40 & 74.47 & 86.29 & 85.01 & 95.11 & 94.60 \\
KaryoNet & 97.52 & 97.38 & 97.36 & 97.17 & 75.12 & 74.32 & 87.46 & 86.92 & \multicolumn{2}{c}{---} & \multicolumn{2}{c}{---} \\
ChromoNeXt & 98.85 & 98.71 & 98.58 & 98.15 & 75.59 & 75.30 & 95.29 & 94.68 & 93.96 & 93.72 & 98.12 & 97.97 \\
\midrule
MANP (U-Net) & 99.14 & 98.91 & 98.95 & 98.49 & 74.75 & 74.45 & 95.44 & 94.82 & \textbf{95.86} & \textbf{95.48} & \textbf{99.16} & \textbf{98.94} \\
MANP + LGRF (U-Net) & 99.32 & 99.16 & 99.17 & 98.77 & 87.36 & 87.17 & 97.14 & 96.70 & \multicolumn{2}{c}{---} & \multicolumn{2}{c}{---} \\
MANP + LGRF (manual) & \textbf{99.66} & \textbf{99.61} & \textbf{99.33} & \textbf{98.98} & \textbf{89.37} & \textbf{89.21} & \textbf{98.12} & \textbf{97.76} & \multicolumn{2}{c}{---} & \multicolumn{2}{c}{---} \\
\bottomrule
\end{tabular*}
\end{table*}

\subsubsection{Centerline extraction methods}
Using manual centerlines as the reference, we compared four automatic methods spanning rule-based path extraction, pixelwise prediction, and deep learning-based curve refinement. Following the banding pattern extraction (BPE) framework~\cite{uzolas2022deep}, we applied Zhang--Suen thinning~\cite{zhang1984fast} to chromosome masks and merged skeleton paths. For each $224\times224$ chromosome image, we thresholded the centerline probability map predicted by U-Net~\cite{ronneberger2015unet} at 0.3 and traced the skeleton of the binary mask. PolySnake~\cite{feng2024polysnake} and DeformCL~\cite{zhao2025deformcl} refined BPE centerlines by iteratively updating the open curve and regressing 2-D control point offsets, respectively.

We trained all three networks for 100 epochs with AdamW using the same 51 karyograms with manual centerlines from Internal (41 for training, 10 for validation). U-Net used a batch size of 16 and an initial learning rate of $10^{-3}$, versus 2 and $2\times10^{-4}$ for both refinement models. We selected checkpoints by minimizing validation binary cross-entropy for U-Net and mean Euclidean distance between predicted and annotated control points for the refiners. We froze all three networks across folds and trained separate classifiers for each centerline source using the same architecture and training protocol.

\subsubsection{Chromosome classification methods}
Our baselines use individual chromosome images, karyotype context, or axial band sequences. ResNet-18~\cite{he2016resnet} and CIR-Net~\cite{lin2022cirnet} classify individual chromosomes, whereas KaryoNet~\cite{xia2023karyonet} also models relationships among chromosomes in the same karyotype. We retained its ResNet-18 backbone, within-image normalization, and relation loss. We reimplemented ChromoNeXt~\cite{wang2026chromonext} as the sequence baseline.

On Internal, we initialized all three image models with ImageNet-pretrained backbones and KaryoNet's Transformer encoder with pretrained DETR-R50 weights. We trained the image models for up to 100 epochs. ResNet-18 and CIR-Net used batches of 40 and an initial learning rate of $5\times10^{-4}$, whereas KaryoNet used one karyogram per batch and an initial learning rate of $10^{-4}$. ChromoNeXt used the same number of epochs, batch size, and initial learning rate as our models.

For joint prediction, we enabled KaryoNet's polarity branch and added binary polarity heads to the other baselines, using the same polarity loss weight as in our model. For image models, the relative heights of the short- and long-arm endpoints after random rotation determined polarity labels. Sequence models followed the direction randomization protocol in Section~\ref{sec:objectives}. Each chromosome's random transformation remained fixed during evaluation.

\subsection{Effect of Centerline Accuracy on Classification}
\label{sec:geometry}

\subsubsection{Comparison of centerline extraction methods}
To examine the relationship between centerline accuracy and chromosome classification, we compared the geometric errors of four automatic centerline extraction methods and evaluated the corresponding classification performance using a model that combines MANP and LGRF. To quantify the displacement of band sampling positions, we aligned the automatic and manually annotated centerlines in the same direction, sampled $T=128$ pairs of corresponding points at equal intervals of normalized arc length, and normalized the mean Euclidean distance between paired points by the length of the manual centerline. In an exploratory analysis, we assessed the geometric accuracy of each method using the root mean square (RMS) of these normalized position errors, defined as
\begin{equation}
\label{eq:geometry_rms}
 \varepsilon_i=\frac{100}{T L_i^{\mathrm{ref}}}\sum_{t=1}^{T}\|\mathbf a_{it}-\mathbf g_{it}\|_2,
 \quad D_{\mathrm{RMS}}=\sqrt{\frac{1}{N}\sum_{i=1}^{N}\varepsilon_i^2}.
\end{equation}
Here, $\mathbf a_{it}$ and $\mathbf g_{it}$ denote the $t$th sampling points on the automatic and manual centerlines of chromosome $i$, respectively, $L_i^{\mathrm{ref}}$ is the length of the manual centerline, $\varepsilon_i$ is the normalized position error expressed as a percentage, and $N$ is the total number of chromosomes.

As shown in Table~\ref{tab:geometry}, lower geometric errors generally coincided with better classification performance. Among the four automatic methods, U-Net yielded the highest classification accuracy on all four datasets, outperforming BPE by 1.96--3.14 percentage points, and achieved both the lowest RMS position error and the highest macro F1 on Internal, External-A, and External-C. Using manually annotated centerlines improved classification accuracy by an average of 0.87 percentage points over U-Net across the four clinical datasets, suggesting that the accuracy of automatic centerline extraction may still limit classification performance.

\begin{figure}[!t]
\centering
\includegraphics[width=\columnwidth]{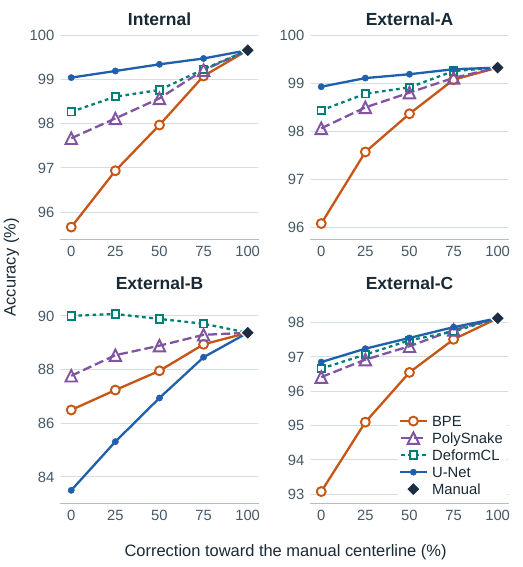}
\caption{Effect of simulated centerline correction on classification accuracy. Each sampling path is interpolated from the automatic estimate (0\%) to the manual reference (100\%, diamond). The classifier trained on manual centerlines and the relative lengths derived from them remain fixed throughout. Vertical scales differ across panels.}
\label{fig:correction}
\end{figure}
\subsubsection{Effect of progressive centerline correction}
Because the choice of centerline affects strip sampling, relative length estimation, and classifier training, the comparisons in Table~\ref{tab:geometry} cannot isolate the effect of sampling path errors on classification. To isolate this effect, we progressively corrected the paths extracted by BPE, PolySnake, DeformCL, and U-Net toward the manual reference while keeping the classifier trained on manual centerlines and the relative lengths derived from them fixed. Let $\mathbf a(u)$ and $\mathbf g(u)$ denote the automatic and manual centerlines, respectively, aligned by normalized arc length $u\in[0,1]$. For each degree of correction, we linearly interpolated between the two centerlines to obtain
\begin{equation}
\label{eq:geometry_correction}
 \mathbf c_{\lambda}(u)=(1-\lambda)\mathbf a(u)+\lambda\mathbf g(u),
\end{equation}
{\spaceskip=.22em plus .09em minus .07em\relax \looseness=-1 where $\lambda\in\{0,0.25,0.5,0.75,1\}$ specifies the degree of correction. At each step, we recomputed the normal vectors and cross-sectional widths along the new path and resampled the strip.\par}

As shown in Fig.~\ref{fig:correction}, classification accuracy increased at every correction step in 15 of the 16 combinations of extraction method and dataset. On Internal, External-A, and External-C, larger initial RMS position errors were associated with greater accuracy gains after full correction, with the largest gains for BPE (3.25--5.05 percentage points) and the smallest for U-Net (0.40--1.28 percentage points), suggesting that centerline errors can limit the classifier's ability to exploit band information. On External-B, however, correcting the U-Net centerlines increased accuracy by 5.87 percentage points, whereas correcting the DeformCL centerlines reduced it by 0.63 percentage points. This divergence may reflect a domain shift associated with differences in specimen type and banding resolution, suggesting that greater geometric accuracy need not translate into better classification across domains. U-Net also showed the largest increase in RMS position error from Internal to External-B (1.47 percentage points), suggesting that pixelwise centerline prediction may be particularly sensitive to changes in image appearance across domains.

\begin{table*}[!t]
\caption{Performance of joint chromosome classification and polarity prediction across methods and clinical datasets (\%). All metrics are averaged over the five fold-specific models. Bold indicates the best result in each column.}
\label{tab:joint}
\centering\footnotesize
\setlength{\tabcolsep}{1.4pt}
\begin{tabular*}{\textwidth}{@{\extracolsep{\fill}}l*{16}{c}@{}}
\toprule
 & \multicolumn{4}{c}{Internal (five-fold CV)} & \multicolumn{4}{c}{External-A} & \multicolumn{4}{c}{External-B} & \multicolumn{4}{c}{External-C} \\
\cmidrule(lr){2-5}\cmidrule(lr){6-9}\cmidrule(lr){10-13}\cmidrule(lr){14-17}
 & \multicolumn{2}{c}{Class} & Polarity & Joint & \multicolumn{2}{c}{Class} & Polarity & Joint & \multicolumn{2}{c}{Class} & Polarity & Joint & \multicolumn{2}{c}{Class} & Polarity & Joint \\
\cmidrule(lr){2-3}\cmidrule(lr){4-4}\cmidrule(lr){5-5}\cmidrule(lr){6-7}\cmidrule(lr){8-8}\cmidrule(lr){9-9}\cmidrule(lr){10-11}\cmidrule(lr){12-12}\cmidrule(lr){13-13}\cmidrule(lr){14-15}\cmidrule(lr){16-16}\cmidrule(lr){17-17}
Method & Acc. & F1 & Acc. & Acc. & Acc. & F1 & Acc. & Acc. & Acc. & F1 & Acc. & Acc. & Acc. & F1 & Acc. & Acc. \\
\midrule
ResNet-18 & 95.45 & 94.97 & 95.06 & 91.11 & 95.41 & 94.76 & 95.66 & 91.53 & 61.66 & 59.92 & 76.90 & 51.40 & 60.83 & 60.26 & 46.17 & 34.80 \\
CIR-Net & 97.30 & 97.15 & 96.75 & 94.46 & 97.41 & 97.03 & 97.39 & 95.02 & 56.75 & 55.66 & 79.60 & 49.28 & 74.68 & 73.79 & 53.97 & 48.36 \\
KaryoNet & 97.79 & 97.78 & 96.28 & 94.42 & 97.58 & 97.44 & 96.31 & 94.26 & 75.99 & 75.34 & 81.10 & 65.27 & 81.07 & 80.53 & 54.84 & 50.74 \\
ChromoNeXt (U-Net) & 97.30 & 96.83 & 96.98 & 95.05 & 96.86 & 96.43 & 97.18 & 95.00 & 62.24 & 62.40 & 87.11 & 57.93 & 91.30 & 90.56 & 94.51 & 88.32 \\
ChromoNeXt (manual) & 98.74 & 98.58 & 98.23 & 97.49 & 97.86 & 97.50 & 98.18 & 96.61 & 70.79 & 70.31 & 92.96 & 68.21 & 93.99 & 93.31 & 96.66 & 92.07 \\
\midrule
SYM-MT (U-Net) & 98.55 & 98.06 & 99.14 & 98.29 & 98.79 & 98.35 & 99.05 & 98.25 & 81.70 & 80.91 & 93.29 & 79.69 & 96.18 & 95.53 & 97.34 & 95.01 \\
SYM-MT (manual) & \textbf{99.51} & \textbf{99.32} & \textbf{99.55} & \textbf{99.23} & \textbf{99.35} & \textbf{99.00} & \textbf{99.39} & \textbf{99.00} & \textbf{88.35} & \textbf{87.96} & \textbf{95.89} & \textbf{86.93} & \textbf{97.93} & \textbf{97.60} & \textbf{98.36} & \textbf{97.00} \\
\bottomrule
\end{tabular*}
\end{table*}

\subsection{Comparison With Existing Classification Methods}
\label{sec:comparison}

As shown in Table~\ref{tab:comparison}, methods that model band sequences outperformed those based on 2-D chromosome images on Internal, with ChromoNeXt achieving the highest accuracy and macro F1 among the baselines. When both methods used manually annotated centerlines, our classifier combining MANP and LGRF achieved a classification accuracy of 99.66\% and a macro F1 score of 99.61\%, surpassing ChromoNeXt by 0.81 and 0.90 percentage points, respectively. Even with centerlines extracted automatically by U-Net, our classifier outperformed all baselines on both metrics.

This advantage persisted in both same-center and cross-center testing. On External-A, External-B, and External-C, the classification accuracy of our model using U-Net centerlines exceeded that of ChromoNeXt using manually annotated centerlines by 0.59, 11.77, and 1.85 percentage points, respectively. Although all methods showed a marked decline in accuracy on External-B, where the banding resolution differed substantially from that of the training data, the decline from Internal was considerably smaller for our classifier (11.97 percentage points) than for ChromoNeXt (23.26 percentage points), suggesting that our classifier generalizes well across banding resolutions.

In five-fold cross-validation on the public \mbox{CIR-Net} dataset, the MANP model without LGRF achieved 99.16\% classification accuracy and a macro F1 score of 98.94\%, outperforming ChromoNeXt by 1.04 and 0.97 percentage points, respectively. In the retrospective transfer evaluation, the MANP model trained on Internal achieved 95.86\% accuracy on the public dataset without further training, surpassing ChromoNeXt by 1.90 percentage points. Together, these results indicate that the proposed band representation remains discriminative and generalizes well across datasets even in the absence of relative length information.

\subsection{Joint Classification and Polarity Prediction}
\label{sec:jointresults}

To evaluate joint prediction when chromosome polarity is unknown, we compared SYM-MT against four multi-task baselines (Table~\ref{tab:joint}). With manually annotated centerlines, our model outperformed all baselines on every metric across the four clinical datasets. On Internal, it achieved 99.51\% classification accuracy, 99.55\% polarity accuracy, and 99.23\% joint accuracy, exceeding the strongest baseline, ChromoNeXt, by 0.77, 1.33, and 1.74 percentage points, respectively. Across the three clinical test sets, gains over the strongest baselines were 1.22--2.93 percentage points in polarity accuracy and 2.39--18.72 points in joint accuracy.

To assess performance with automatically extracted centerlines, we kept both sequence models frozen, replaced manual centerlines with those extracted by U-Net, and recomputed relative lengths for our model. Although joint accuracy declined for both models, our model still surpassed all multi-task baselines on this metric across the four clinical datasets, and its gains over ChromoNeXt with manual centerlines (1.64, 11.48, and 2.94 percentage points on External-A, External-B, and External-C, respectively) indicate that it generalizes well across datasets even with U-Net centerlines.

\subsection{Ablation Studies}
\label{sec:ablation}
\begin{table}[!t]
\caption{Ablation of band representation and LGRF on Internal. Classification scores are five-fold means $\pm$ SD (\%). Bold marks the best results per centerline source.}
\label{tab:ablation}
\centering\footnotesize
\setlength{\tabcolsep}{2.4pt}
\begin{tabular*}{\columnwidth}{@{\extracolsep{\fill}}lccr@{}}
\toprule
Representation & Acc. $\uparrow$ & F1 $\uparrow$ & Errors $\downarrow$ \\
\midrule
\multicolumn{4}{@{}l}{\textit{Manual centerline}} \\
Grayscale median & 99.17$\pm$0.54 & 98.94$\pm$0.70 & 44 \\
Projection + mean & 99.38$\pm$0.57 & 99.11$\pm$0.86 & 33 \\
MANP & 99.57$\pm$0.27 & 99.50$\pm$0.38 & 23 \\
MANP + LGRF & \textbf{99.66}$\pm$0.31 & \textbf{99.61}$\pm$0.43 & \textbf{18} \\
\midrule
\multicolumn{4}{@{}l}{\textit{U-Net centerline}} \\
Grayscale median & 98.68$\pm$0.59 & 98.43$\pm$0.65 & 70 \\
Projection + mean & 99.10$\pm$0.61 & 98.87$\pm$0.69 & 48 \\
MANP & 99.14$\pm$0.43 & 98.91$\pm$0.46 & 46 \\
MANP + LGRF & \textbf{99.32}$\pm$0.44 & \textbf{99.16}$\pm$0.60 & \textbf{36} \\
\bottomrule
\end{tabular*}
\end{table}

We conducted ablation studies on Internal to assess the contributions of band representation, LGRF, and SYM-MT, including its CCP head.

\subsubsection{Effect of band representation}
To assess how cross-sectional aggregation affects classification, we used the same InceptionTime architecture to compare band sequences derived from median cross-sectional intensities (Grayscale median), mean pooling of projected convolutional features (Projection + mean), and MANP (Table~\ref{tab:ablation}).

With both manual and U-Net centerlines, mean pooling of projected features improved accuracy and macro F1 over the grayscale median. Relative to this baseline, MANP reduced classification errors across the five folds by 30.3\% with manual centerlines and 4.2\% with U-Net centerlines. These results suggest that adaptively combining local band features across transverse regions while preserving the overall cross-sectional response makes band sequences more discriminative. The larger gain with manual centerlines suggests that accurate cross-sectional sampling may help the classifier exploit local band information more effectively.

\subsubsection{Effect of length-guided reorganization of band features}
Adding LGRF to MANP further improved accuracy and macro F1, reducing classification errors from 23 to 18 with manual centerlines and from 46 to 36 with U-Net centerlines, a 21.7\% reduction in both cases (Table~\ref{tab:ablation}).

\begin{figure}[!t]
\centering
\includegraphics[width=\columnwidth]{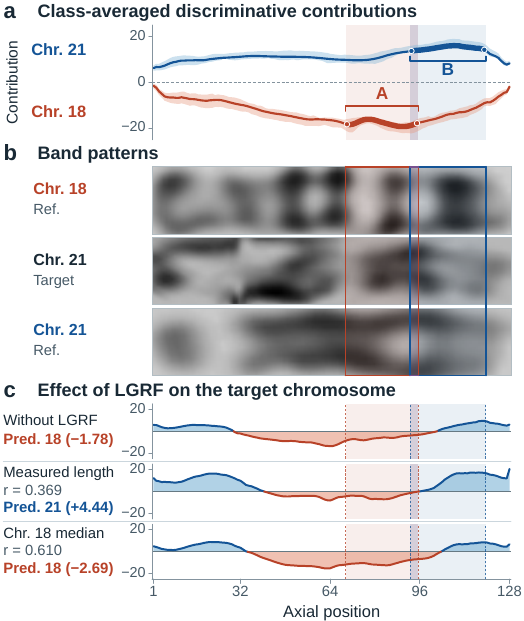}
\caption{Effect of LGRF on local band evidence. (a) Class means and interquartile ranges of the Difference CAM $D(t)$ without LGRF. Negative values favor chromosome~18 and positive values favor chromosome~21. Reference regions A and B span the respective trough and peak. (b) The target chromosome~21 (middle) resembles the chromosome~18 reference (top) in A and the chromosome~21 reference (bottom) in B. (c) LGRF corrects the prediction from 18 to 21 at the measured relative length $r$. Replacing only $r$ with the chromosome~18 median restores the original prediction. Parentheses give the logit difference $z_{21}^{\mathrm{cls}}-z_{18}^{\mathrm{cls}}$.}
\label{fig:length_contributions}
\end{figure}

To examine how relative length influences the interpretation of similar local banding patterns, we used Difference CAM to compare the contributions of individual axial positions with and without LGRF for a chromosome~21 that MANP alone misclassified as chromosome~18 (Fig.~\ref{fig:length_contributions}). Drawing on class activation mapping (CAM)~\cite{zhou2016learning} and the pairwise comparison principle of Finer-CAM~\cite{zhang2025finercam}, we took the signed difference between the two raw activation maps~\cite{piland2025divisive}.

Let $\mathbf f_t$ denote the final feature vector at axial position $t$, and let $\mathbf w_c$ and $b_c$ denote the classifier weights and bias for class $c$, respectively. The Difference CAM is
\begin{equation}
\label{eq:band_contribution}
    D(t)=\operatorname{CAM}_{21}(t)-\operatorname{CAM}_{18}(t)=(\mathbf w_{21}-\mathbf w_{18})^\top\mathbf f_t.
\end{equation}
With global average pooling, the corresponding logit difference is
\begin{equation}
\label{eq:band_difference}
    z_{21}^{\mathrm{cls}}-z_{18}^{\mathrm{cls}}=\frac{1}{T}\sum_{t=1}^{T}D(t)+b_{21}-b_{18}.
\end{equation}

We averaged the Difference CAMs without LGRF over 46 chromosomes per class from other karyograms in the same validation fold. The trough for chromosome~18 and the peak for chromosome~21 guided the selection of reference regions~A and~B, respectively (Fig.~\ref{fig:length_contributions}(a)). For each class, we selected the strip closest to the mean strip as a reference (Fig.~\ref{fig:length_contributions}(b)). In region~A, the target showed a light-to-dark transition similar to that of chromosome~18, whereas in region~B, the dark band position and intensity profile more closely resembled those of chromosome~21.

Without LGRF, features in region~A strongly favored chromosome~18, and the model misclassified the target accordingly (Fig.~\ref{fig:length_contributions}(c)). With LGRF, support for chromosome~18 weakened in region~A while support for chromosome~21 strengthened in region~B, and the model correctly identified the target as chromosome~21. When we held the strip and model weights fixed and replaced only the measured relative length ($r=0.369$) with the median for chromosome~18 in the training folds ($r=0.610$), the logit difference fell from $+4.44$ to $-2.69$ and the prediction reverted to chromosome~18. In this example, relative length changed the balance of local band evidence between the two classes, thereby altering the final prediction.

\begin{table}[!t]
\caption{Ablation of SYM-MT on Internal. All scores are five-fold means $\pm$ SD (\%). Bold marks the best results with randomized reading directions.}
\label{tab:jointablation}
\centering\footnotesize
\setlength{\tabcolsep}{1pt}
\begin{tabular*}{\columnwidth}{@{\extracolsep{\fill}}lcccc@{}}
\toprule
 & \multicolumn{2}{c}{Classification} & Polarity & Joint \\
\cmidrule(lr){2-3}\cmidrule(lr){4-4}\cmidrule(l){5-5}
Model & Acc. & F1 & Acc. & Acc. \\
\midrule
\multicolumn{5}{@{}l}{\textit{Fixed direction (reference)}} \\
MANP + LGRF & 99.66$\pm$0.31 & 99.61$\pm$0.43 & --- & --- \\
\midrule
\multicolumn{5}{@{}l}{\textit{Random direction}} \\
Reversal augmentation & 99.33$\pm$0.30 & 99.18$\pm$0.41 & --- & --- \\
SYM-MT w/o CCP & \textbf{99.55}$\pm$0.32 & \textbf{99.37}$\pm$0.48 & 99.33$\pm$0.17 & 99.10$\pm$0.19 \\
SYM-MT & 99.51$\pm$0.39 & 99.32$\pm$0.56 & \textbf{99.55}$\pm$0.21 & \textbf{99.23}$\pm$0.36 \\
\bottomrule
\end{tabular*}
\end{table}

\subsubsection{Ablation of SYM-MT}
To assess SYM-MT when polarity was unknown, we used manual centerlines throughout and chose as our reference the single-task classifier that always read the sequence from the short-arm end. With randomized reading directions, we compared single-task classification with reversal augmentation, a variant that replaces CCP with a linear polarity head (SYM-MT w/o CCP), and the full SYM-MT model (Table~\ref{tab:jointablation}).

Despite reversal augmentation during training, single-task accuracy fell from 99.66\% with a fixed reading direction to 99.33\% when polarity was unknown. The variant without CCP narrowed this gap, raising accuracy to 99.55\%. Replacing the linear head with CCP reduced polarity and joint prediction errors across the five folds by 33.3\% and 14.6\%, respectively, while leaving both classification metrics virtually unchanged, indicating that class information aids polarity prediction.

\section{Discussion}
\label{sec:discussion}

Chromosome classification depends largely on which bands occur together and in what order. Sampling along the centerline helps preserve band order and relative spacing across chromosome shapes, which may explain why InceptionTime, using only median cross-sectional intensities along either manually annotated or U-Net-extracted centerlines, outperformed all evaluated 2-D image classifiers on Internal. Yet the discriminative value of local band features also depends on overall chromosome morphology. When classes share similar local banding patterns, relative length provides a global cue for assessing the relevance of these features (Fig.~\ref{fig:length_contributions}). Likewise, because arm ratios and band arrangements vary across classes, class information helps interpret directional banding cues and thus improves polarity prediction. Although automatic centerlines support accurate classification, the larger gains from MANP with manual centerlines suggest that exploiting fine banding details may require more precise sampling. Future work should therefore improve the generalizability of centerline extraction across imaging conditions and the robustness of sequence models to geometric errors in the centerline.

\section{Conclusion}
\label{sec:conclusion}

{\spaceskip=.24em plus .12em minus .08em\relax We proposed a discriminative framework for predicting chromosome class and polarity from centerline-based band sequences. To evaluate automatic centerlines for band sampling, we compared extraction methods and found a mean classification accuracy gap of 0.87 percentage points between U-Net and manual centerlines. To enhance sequence discriminability, MANP preserves local band cues by adaptively pooling complementary cross-sectional features, while LGRF uses relative length to guide the interpretation of local banding patterns. When polarity is unknown, SYM-MT combines bidirectional sequence modeling with class-conditioned polarity prediction to ensure classification invariance and polarity equivariance under sequence reversal. Multicenter experiments confirmed the framework's effectiveness and generalizability for both tasks.\par}
\providecommand{\BIBdecl}{\spaceskip=.22em plus .12em minus .08em\relax \setlength{\itemsep}{0pt minus .8pt}}

\section*{Acknowledgments}
This work was supported by Science and Technology Projects of Xizang Autonomous Region, China, under Grant ZYYD2027000037.


\begin{thebibliography}{10}
\providecommand{\url}[1]{#1}
\csname url@samestyle\endcsname
\providecommand{\newblock}{\relax}
\providecommand{\bibinfo}[2]{#2}
\providecommand{\BIBentrySTDinterwordspacing}{\spaceskip=0pt\relax}
\providecommand{\BIBentryALTinterwordstretchfactor}{4}
\providecommand{\BIBentryALTinterwordspacing}{\spaceskip=\fontdimen2\font plus
\BIBentryALTinterwordstretchfactor\fontdimen3\font minus
  \fontdimen4\font\relax}
\providecommand{\BIBforeignlanguage}[2]{{%
\expandafter\ifx\csname l@#1\endcsname\relax
\typeout{** WARNING: IEEEtran.bst: No hyphenation pattern has been}%
\typeout{** loaded for the language `#1'. Using the pattern for}%
\typeout{** the default language instead.}%
\else
\language=\csname l@#1\endcsname
\fi
#2}}
\providecommand{\BIBdecl}{\relax}
\BIBdecl

\bibitem{qin2019varifocal}
Y.~Qin \emph{et~al.}, ``{Varifocal-Net}: A chromosome classification approach
  using deep convolutional networks,'' \emph{IEEE Trans. Med. Imag.}, vol.~38,
  no.~11, pp. 2569--2581, 2019.

\bibitem{xia2023karyonet}
C.~Xia \emph{et~al.}, ``{KaryoNet}: Chromosome recognition with end-to-end
  combinatorial optimization network,'' \emph{IEEE Trans. Med. Imag.}, vol.~42,
  no.~10, pp. 2899--2911, 2023.

\bibitem{chen2024karyoxpert}
S.~Chen \emph{et~al.}, ``{KaryoXpert}: An accurate chromosome segmentation and
  classification framework for karyotyping analysis without training with
  manually labeled metaphase-image mask annotations,'' \emph{Comput. Biol.
  Med.}, vol. 177, 2024, {Art. no.~108601}.

\bibitem{yunis1976high}
J.~J. Yunis, ``High resolution of human chromosomes,'' \emph{Science}, vol.
  191, no. 4233, pp. 1268--1270, 1976.

\bibitem{silva2019european}
M.~Silva \emph{et~al.}, ``European guidelines for constitutional cytogenomic
  analysis,'' \emph{Eur. J. Hum. Genet.}, vol.~27, no.~1, pp. 1--16, 2019.

\bibitem{yang2010tutorial}
X.~Yang, D.~Wen, X.~Wu, Z.~Zhao, J.~Lacny, and C.~Tseng, ``A comprehensive
  cytogenetics tutorial program, encompassing changeable {G}-band
  resolutions,'' \emph{Comput. Methods Programs Biomed.}, vol.~99, no.~1, pp.
  66--74, 2010.

\bibitem{li2024straightening}
J.~Li \emph{et~al.}, ``Masked conditional variational autoencoders for
  chromosome straightening,'' \emph{IEEE Trans. Med. Imag.}, vol.~43, no.~1,
  pp. 216--228, 2024.

\bibitem{wang2026chromonext}
J.~Wang, Y.-H. Huang, S.~Li, X.~Fang, R.-G. Xie, and S.-L. Lo, ``{ChromoNeXt}:
  Morphology-invariant {1-D} axial modeling with large-kernel convolutions for
  chromosome classification,'' \emph{IEEE Access}, vol.~14, pp.
  107\,443--107\,458, 2026.

\bibitem{groen1989descriptors}
F.~C.~A. Groen, T.~K. ten Kate, A.~W.~M. Smeulders, and I.~T. Young, ``Human
  chromosome classification based on local band descriptors,'' \emph{Pattern
  Recognit. Lett.}, vol.~9, no.~3, pp. 211--222, 1989.

\bibitem{piper1989feature}
J.~Piper and E.~Granum, ``On fully automatic feature measurement for banded
  chromosome classification,'' \emph{Cytometry}, vol.~10, no.~3, pp. 242--255,
  1989.

\bibitem{lundsteen1979transitions}
C.~Lundsteen and E.~Granum, ``Description of chromosome banding patterns by
  band transition sequences: A new basis for automated chromosome analysis,''
  \emph{Clin. Genet.}, vol.~15, no.~5, pp. 418--429, 1979.

\bibitem{wang2026axialformer}
J.~Wang, Y.~Liu, S.~Li, X.~Fang, R.-g. Xie, and S.-l. Lo,
  ``{ChromoAxialFormer}: A chromosome axial adaptive transformer for karyotype
  analysis,'' \emph{Biomed. Signal Process. Control}, vol. 119, 2026, {Art.
  no.~109842}.

\bibitem{wang2009automated}
X.~Wang, B.~Zheng, S.~Li, J.~J. Mulvihill, M.~C. Wood, and H.~Liu, ``Automated
  classification of metaphase chromosomes: Optimization of an adaptive
  computerized scheme,'' \emph{J. Biomed. Inform.}, vol.~42, no.~1, pp. 22--31,
  2009.

\bibitem{lu2026dvd}
Z.~Lu, S.~Thorat, R.~M. Cichy, and T.~C. Kietzmann, ``Adopting a human
  developmental visual diet yields robust and shape-based {AI} vision,''
  \emph{Nat. Mach. Intell.}, vol.~8, no.~5, pp. 735--748, 2026.

\bibitem{drouin1991condensation}
R.~Drouin, N.~Lemieux, and C.~L. Richer, ``Chromosome condensation from
  prophase to late metaphase: Relationship to chromosome bands and their
  replication time,'' \emph{Cytogenet. Cell Genet.}, vol.~57, no. 2--3, pp.
  91--99, 1991.

\bibitem{howe2014chromosome}
B.~Howe, A.~Umrigar, and F.~Tsien, ``Chromosome preparation from cultured
  cells,'' \emph{J. Vis. Exp.}, no.~83, 2014, {Art. no.~e50203}.

\bibitem{wang2003enhancement}
Y.-P. Wang, Q.~Wu, K.~R. Castleman, and Z.~Xiong, ``Chromosome image
  enhancement using multiscale differential operators,'' \emph{IEEE Trans. Med.
  Imag.}, vol.~22, no.~5, pp. 685--693, 2003.

\bibitem{yang2026chroma}
C.~Yang \emph{et~al.}, ``A comprehensive foundation model for generalizable
  cytogenetics in precision oncology with {CHROMA},'' \emph{npj Precis.
  Oncol.}, vol.~10, no.~1, 2026, {Art. no.~187}.

\bibitem{ritter2001polarity}
G.~Ritter and C.~Pesch, ``Polarity-free automatic classification of
  chromosomes,'' \emph{Comput. Stat. Data Anal.}, vol.~35, no.~3, pp. 351--372,
  2001.

\bibitem{rath2024geometrical}
M.~Rath and A.~P. Condurache, ``Boosting deep neural networks with geometrical
  prior knowledge: A survey,'' \emph{Artif. Intell. Rev.}, vol.~57, no.~4,
  2024, {Art. no.~95}.

\bibitem{wang2024integral}
J.~Wang \emph{et~al.}, ``An integral {R}-banded karyotype analysis system of
  bone marrow metaphases based on deep learning,'' \emph{Arch. Pathol. Lab.
  Med.}, vol. 148, no.~8, pp. 905--913, 2024.

\bibitem{lin2022cirnet}
C.~Lin \emph{et~al.}, ``{CIR-Net}: Automatic classification of human chromosome
  based on {Inception-ResNet} architecture,'' \emph{IEEE/ACM Trans. Comput.
  Biol. Bioinformatics}, vol.~19, no.~3, pp. 1285--1293, 2022.

\bibitem{cai2026gcrl}
L.~Cai \emph{et~al.}, ``{G-CRL}: Multi-center robust chromosome identification
  via {G}-band contrastive reconstruction learning,'' in \emph{Pattern
  Recognition and Computer Vision ({PRCV} 2025)}, ser. Lecture Notes in
  Computer Science, vol. 16285.\hskip 1em plus 0.5em minus 0.4em\relax
  Singapore: Springer, 2026, pp. 479--493.

\bibitem{kao2008profile}
J.-h. Kao, J.-h. Chuang, and T.~Wang, ``Chromosome classification based on the
  band profile similarity along approximate medial axis,'' \emph{Pattern
  Recognit.}, vol.~41, no.~1, pp. 77--89, 2008.

\bibitem{zhang2021interleaved}
J.~Zhang \emph{et~al.}, ``Chromosome classification and straightening based on
  an interleaved and multi-task network,'' \emph{IEEE J. Biomed. Health
  Inform.}, vol.~25, no.~8, pp. 3240--3251, 2021.

\bibitem{ismailfawaz2020inceptiontime}
H.~Ismail~Fawaz \emph{et~al.}, ``{InceptionTime}: Finding {AlexNet} for time
  series classification,'' \emph{Data Min. Knowl. Discov.}, vol.~34, no.~6, pp.
  1936--1962, 2020.

\bibitem{perez2018film}
E.~Perez, F.~Strub, H.~de~Vries, V.~Dumoulin, and A.~Courville, ``{FiLM}:
  Visual reasoning with a general conditioning layer,'' in \emph{Proc. AAAI
  Conf. Artif. Intell.}, vol.~32, no.~1, 2018, pp. 3942--3951.

\bibitem{uzolas2022deep}
L.~Uzolas, J.~Rico, P.~Coup{\'e}, J.~C. SanMiguel, and G.~Cserey, ``Deep
  anomaly generation: An image translation approach of synthesizing abnormal
  banded chromosome images,'' \emph{IEEE Access}, vol.~10, pp.
  59\,090--59\,098, 2022.

\bibitem{zhang1984fast}
T.~Y. Zhang and C.~Y. Suen, ``A fast parallel algorithm for thinning digital
  patterns,'' \emph{Commun. ACM}, vol.~27, no.~3, pp. 236--239, 1984.

\bibitem{ronneberger2015unet}
O.~Ronneberger, P.~Fischer, and T.~Brox, ``{U-Net}: Convolutional networks for
  biomedical image segmentation,'' in \emph{Proc. Int. Conf. Med. Image Comput.
  Comput.-Assist. Intervent. (MICCAI)}, 2015, pp. 234--241.

\bibitem{feng2024polysnake}
H.~Feng \emph{et~al.}, ``Recurrent generic contour-based instance segmentation
  with progressive learning,'' \emph{IEEE Trans. Circuits Syst. Video
  Technol.}, vol.~34, no.~9, pp. 7947--7961, 2024.

\bibitem{zhao2025deformcl}
Z.~Zhao \emph{et~al.}, ``{DeformCL}: Learning deformable centerline
  representation for vessel extraction in {3D} medical image,'' in \emph{Proc.
  IEEE/CVF Conf. Comput. Vis. Pattern Recognit. (CVPR)}, 2025, pp.
  30\,896--30\,905.

\bibitem{he2016resnet}
K.~He, X.~Zhang, S.~Ren, and J.~Sun, ``Deep residual learning for image
  recognition,'' in \emph{Proc. IEEE Conf. Comput. Vis. Pattern Recognit.
  (CVPR)}, 2016, pp. 770--778.

\bibitem{zhou2016learning}
B.~Zhou, A.~Khosla, A.~Lapedriza, A.~Oliva, and A.~Torralba, ``Learning deep
  features for discriminative localization,'' in \emph{Proc. IEEE Conf. Comput.
  Vis. Pattern Recognit. (CVPR)}, 2016, pp. 2921--2929.

\bibitem{zhang2025finercam}
Z.~Zhang \emph{et~al.}, ``{Finer-CAM}: Spotting the difference reveals finer
  details for visual explanation,'' in \emph{Proc. IEEE/CVF Conf. Comput. Vis.
  Pattern Recognit. (CVPR)}, 2025, pp. 9611--9620.

\bibitem{piland2025divisive}
J.~Piland, C.~Sweet, and A.~Czajka, ``Divisive decisions: Improving
  salience-based training for generalization in binary classification tasks,''
  \emph{arXiv preprint arXiv:2507.17000}, 2025.

\end{thebibliography}
\end{document}